\PassOptionsToPackage{unicode}{hyperref}
\PassOptionsToPackage{hyphens}{url}
\documentclass[
9pt,
a4paper,
twocolumn]{extarticle}
\usepackage{amsmath,amssymb}
\usepackage{iftex}
\ifPDFTeX
\usepackage[T1]{fontenc}
\usepackage[utf8]{inputenc}
\usepackage{textcomp} 
\else 
\usepackage{unicode-math} 
\defaultfontfeatures{Scale=MatchLowercase}
\defaultfontfeatures[\rmfamily]{Ligatures=TeX,Scale=1}
\fi
\ifPDFTeX\else
\fi
\IfFileExists{upquote.sty}{\usepackage{upquote}}{}
\IfFileExists{microtype.sty}{
	\usepackage[]{microtype}
	\UseMicrotypeSet[protrusion]{basicmath} 
}{}
\makeatletter
\@ifundefined{KOMAClassName}{
	\IfFileExists{parskip.sty}{%
		\usepackage{parskip}
	}{
		\setlength{\parindent}{0pt}
		\setlength{\parskip}{6pt plus 2pt minus 1pt}}
}{
	\KOMAoptions{parskip=half}}
\makeatother
\usepackage{xcolor}
\usepackage{graphicx}
\makeatletter
\def\maxwidth{\ifdim\Gin@nat@width>\linewidth\linewidth\else\Gin@nat@width\fi}
\def\maxheight{\ifdim\Gin@nat@height>\textheight\textheight\else\Gin@nat@height\fi}
\makeatother
\setkeys{Gin}{width=\maxwidth,height=\maxheight,keepaspectratio}
\makeatletter
\def\fps@figure{htbp}
\makeatother
\usepackage[a4paper,top=20mm,bottom=20mm,left=16mm,right=16mm,columnsep=7mm]{geometry}
\usepackage{xcolor}
\usepackage{caption}
\usepackage{pifont}
\DeclareCaptionLabelSeparator{bar}{ \textbar\ }
\usepackage{booktabs,longtable,array}
\usepackage{graphicx}
\setkeys{Gin}{width=\linewidth,keepaspectratio}
\usepackage{titlesec}
\titleformat{\section}{\sffamily\bfseries\addfontfeatures{Scale=1}\fontsize{11pt}{13pt}\selectfont}{}{0pt}{}
\titleformat{\subsection}{\bfseries\fontsize{10pt}{12pt}\selectfont}{}{0pt}{}
\titlespacing*{\section}{0pt}{11pt}{4pt}
\titlespacing*{\subsection}{0pt}{7pt}{3pt}
\usepackage{fontspec}
\makeatletter
\newcommand{\affiliationline}[2]{%
    \textsuperscript{#1}\,#2\enspace
}
\renewcommand{\maketitle}{%
	\twocolumn[{%
		{\raggedright
			{\sffamily\bfseries\addfontfeatures{Scale=1}%
				\fontsize{17pt}{20pt}\selectfont\@title\par}%
			\vspace{6pt}%
			{\fontsize{10pt}{12pt}\selectfont\@author\par}}%
		\vspace{3pt}{\raggedright\fontsize{8pt}{9.2pt}\selectfont
			\paperaffiliations
			\par\vspace{2pt}\affiliationline{$\ast$}{Corresponding author: Jie Xu (\href{mailto:xujie@cuhk.edu.cn}{xujie@cuhk.edu.cn}).}\par}%
		\vspace{8pt}%
		{\noindent\bfseries\fontsize{9.2pt}{11.4pt}\selectfont\paperabstract\par}%
		\vspace{11pt}%
	}]%
}
\makeatother
\usepackage{etoolbox}
\AtBeginEnvironment{longtable}{\footnotesize}
\usepackage{abstract}

\usepackage{float}
\usepackage{placeins}
\usepackage{stfloats}
\usepackage{needspace}
\usepackage{balance}
\ifLuaTeX
\usepackage{selnolig}  
\fi
\usepackage[super,sort&compress,numbers]{natbib}

\IfFileExists{bookmark.sty}{\usepackage{bookmark}}{\usepackage{hyperref}}
\IfFileExists{xurl.sty}{\usepackage{xurl}}{} 
\hypersetup{
	pdftitle={An AI scientist for verifiable wireless communications research},
	pdfauthor={Yuan Guo, Zixiang Ren, Xianghao Yu, Han Hu, Liang Hong and Jie Xu},
	colorlinks=true,
	allcolors=black,
	linkcolor=red,
	pdfcreator={LaTeX via pandoc}}

\title{An AI scientist for verifiable\\wireless communications research}
\author{Yuan Guo\textsuperscript{1}, Zixiang Ren\textsuperscript{2}, Xianghao Yu\textsuperscript{3}, Han Hu\textsuperscript{4}, Liang Hong\textsuperscript{5} and Jie Xu\textsuperscript{1,$\ast$}}
\newcommand{\paperaffiliations}{%
    \affiliationline{1}{School of Science and Engineering, Shenzhen Future Network of Intelligence Institute, and Guangdong Provincial Key Laboratory of Future Networks of Intelligence, The Chinese University of Hong Kong, Shenzhen, Guangdong, China.}%
    \affiliationline{2}{Department of Electrical and Computer Engineering, National University of Singapore, Singapore.}%
    \affiliationline{3}{Department of Electrical Engineering, City University of Hong Kong, Hong Kong, China.}%
    \affiliationline{4}{School of Information and Electronics, Beijing Institute of Technology, Beijing, China.}%
    \affiliationline{5}{School of Pharmaceutical Sciences, Sun Yat-sen University, Guangzhou, China.}%
}
\date{}

\newcommand{\paperabstract}{Automating wireless communications research requires mathematically and physically consistent models, realistic channel simulations, and verifiable results. Here we present WiScientist, a wireless AI scientist that autonomously identifies open research problems from the literature, conducts scientific studies, and produces manuscripts accompanied by code, numerical data, and verification records. WiScientist supports studies spanning optimization-based system design and performance analysis, incorporating both statistical channel models and site-specific ray tracing. At its core, WiScientist pairs an off-the-shelf large language model coding agent with an independent research harness comprising a research contract and a controller. The contract governs research problem identification and formulation, algorithm design, code generation, and tool use, and requires simulation-based validation of all analytical results. The controller enforces the contract, preregisters benchmarks and performance criteria before experimentation, verifies research results, and explicitly links each reported numerical result to its underlying computation. Across six research topics in sixth-generation (6G) wireless communications, WiScientist completed 40 studies, of which 34 resulted in manuscripts recommended for acceptance by the Stanford Agentic Reviewer. All 40 studies yielded results that were traceable to their underlying computations and reproducible by rerunning the associated code. By contrast, without the controller, the same coding agent achieved traceability in 29 of 35 completed studies and reproducibility in 17. When provided with only research problem statements, the agent achieved traceability in 6 of 40 studies and reproducibility in 24. On a 100-point rubric assessing manuscript quality, traceability, and reproducibility, evaluations by eight language models yielded a mean score of 81.4 for WiScientist, compared with 74.5 for the agent without the controller and 70.2 for the agent given only problem statements.}

\begin{document}
	\maketitle
	Wireless communications have profoundly transformed society over the past few decades, evolving from a means of carrying voice calls to a technology connecting billions of people and machines. Sixth-generation (6G) wireless networks are expected to extend this transformation beyond connectivity, enabling networks to sense the physical world and deliver intelligence wherever it is needed, whether on the ground, in the air or in space.\cite{itur2023imt2030,saad2020vision6g} Wireless networks are thus emerging as a critical infrastructure for the era of artificial intelligence (AI). To realize this vision, a wide range of emerging technologies are being explored, including networked sensing\cite{liu2022integratedSensing} and cellular-connected unmanned aerial vehicles (UAVs), flexible-position antennas such as movable\cite{zhu2024movableAntennas} and pinching antennas,\cite{ding2025pinchingAntennas} near-field communications\cite{cui2023nearFieldMimo} with channel knowledge maps,\cite{zeng2021channelKnowledgeMap} satellite communications,\cite{kodheli2021satelliteSurvey} cell-free massive MIMO,\cite{ngo2017cellFreeMimo} and reconfigurable intelligent surfaces,\cite{wu2020reflectingSurface} each presenting its own set of open research problems.

	Realizing the full potential of these technologies, however, requires extensive research that remains largely dependent on human expertise. The development and eventual deployment of wireless technologies build on numerous theoretical and numerical studies, in which researchers develop mathematical models of radio propagation and system operation, characterize achievable performance, design algorithms and validate their findings through simulations, often long before any hardware is built. Each of these steps requires expert judgement to assess whether the models faithfully capture the underlying physics, whether the mathematical derivations are sound, whether the simulated channels accurately represent real-world propagation environments, and whether the reported performance gains are supported by reliable and reproducible evidence. Automating this research process while preserving scientific rigour therefore holds great promise for accelerating wireless innovation towards 6G and beyond.

	Agents built on large language models (LLMs) have emerged as a promising approach to automating scientific research across diverse disciplines.\cite{zheng2025automationAutonomy,qu2026crisprGpt,chen2026xrayScientist} For instance, LLM agents have been used to generate hypotheses in biomedicine,\cite{swanson2025virtualLab,gottweis2026coScientist,ghareeb2026robin,huang2026biomni} plan and execute experiments in chemistry and materials science,\cite{boiko2023chemicalResearch,bran2024chemistryTools,shi2026materialsResearch} discover new mathematical constructions and algorithms,\cite{romeraParedes2024mathematicalDiscoveries,novikov2025alphaEvolve} and conduct end-to-end research in machine learning,\cite{schmidgall2025agentLaboratory} from initial idea generation to final manuscript preparation, without human intervention.\cite{lu2026aiResearch} These advances motivate the exploration of LLM agents to automate and accelerate wireless communications research. Wireless communications is particularly well suited to research automation, as much of its theoretical and algorithmic research relies on mathematical analysis and numerical simulation, supported by mature optimization toolchains and recent advances in channel simulation platforms such as Sionna.\cite{hoydis2022sionna} For such studies, hypotheses can be formulated and tested entirely in software without requiring physical experiments, making it possible, in principle, for LLM agents to automate the entire research process. Despite this promise, the potential of LLM agents for wireless research automation remains largely unexplored. Existing studies have primarily focused on benchmarking LLMs on wireless communications tasks\cite{zhou2025telecommunicationsSurvey,tong2026wirelessBench} and applying them to the development of individual algorithms,\cite{aitAoudia2026telcoEngineer} with only preliminary efforts towards automating end-to-end research in wireless system optimization.\cite{guo2026wara,guo2026trustworthyAutoResearch}

	Conducting trustworthy and verifiable autonomous research in wireless communications, however, requires addressing three key challenges. The first is to ensure mathematical and physical consistency. Wireless research is founded on the mathematical modeling of physical systems. Accordingly, system models must conform to the underlying physics, achievable performance must respect fundamental information-theoretic limits, and analytical results must be corroborated by simulations. LLMs, however, may generate seemingly rigorous derivations that are inconsistent with the underlying system models or simulation code.\cite{huang2024selfCorrection} The second is to ensure the realism of models and simulations. Wireless channel modeling approaches range from statistical models characterizing classes of propagation environments to site-specific ray tracing capturing individual physical environments.\cite{zeng2021channelKnowledgeMap,hoydis2023sionnaRt} The selection of appropriate models and simulation configurations must reflect the research problem and intended deployment scenarios. The third is to ensure the verifiability of research results. LLM-generated manuscripts may contain fabricated references, irreproducible numerical results, and evaluation criteria modified after experimental outcomes are observed.\cite{walters2023bibliographicCitations,beel2025sakana,bianchi2026agents4Science} Trustworthy autonomous research therefore requires that evaluation criteria be established prior to experimentation and that reported numerical results be traceable to their underlying computations\cite{ifargan2025dataToPaper} and reproducible by re-executing the associated code.

\begin{figure*}[!t]
		\centering
		\includegraphics[width=0.98\textwidth]{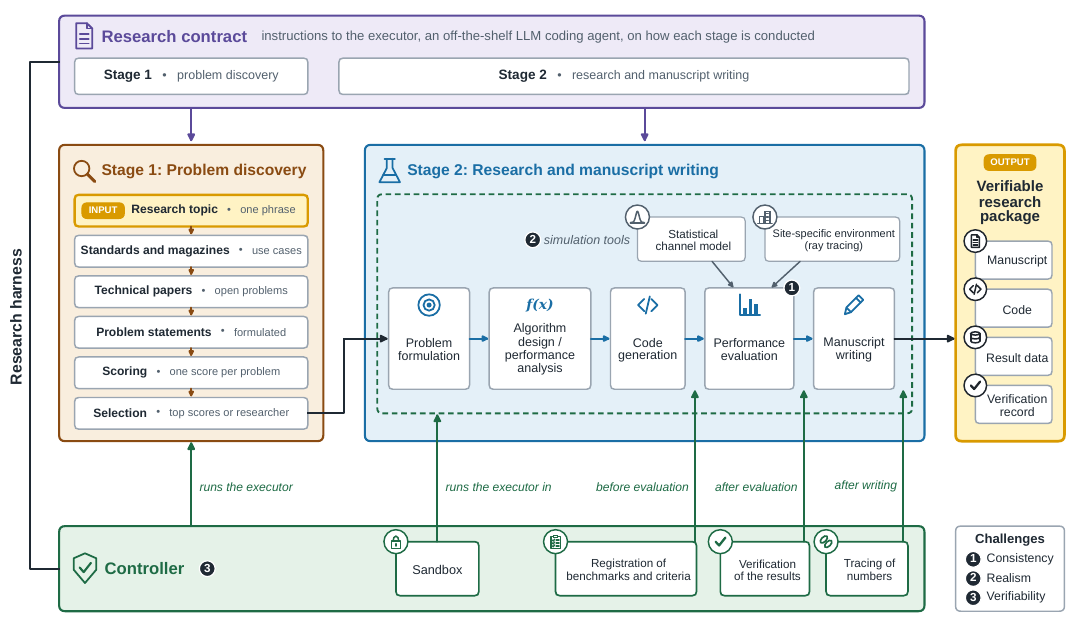}
		\caption{\textbf{Architecture of WiScientist.} An off-the-shelf LLM coding agent, termed the executor, operates under a research harness that comprises a research contract and a controller. In Stage 1, problem discovery, the executor reads the standards, magazines, and technical papers of a research topic, proposes research problems, writes a problem statement for each and scores them, after which the problems to be studied are selected by score or by a researcher. In Stage 2, research and manuscript writing, the executor conducts a complete study for each selected problem, from problem formulation to manuscript writing. The research contract specifies how each stage is conducted. The controller, a program independent of the LLM, runs the executor in a sandbox, registers the benchmarks and the performance criteria before the evaluation, verifies the results after the evaluation and traces every reported number after writing. The numbered markers indicate where the three challenges are addressed, namely \ding{182} consistency, \ding{183} realism and \ding{184} verifiability. Each study yields a verifiable research package.}
		\label{fig:architecture}
	\end{figure*}

	To address these challenges, we present WiScientist, which is, to the best of our knowledge, the first AI scientist that conducts end-to-end autonomous research in wireless communications while ensuring that all reported results are traceable and reproducible. In WiScientist, an off-the-shelf LLM coding agent, termed the executor, operates under a dedicated research harness (Fig.~\ref{fig:architecture}). Given an initial research topic, WiScientist identifies open problems from the literature, conducts a complete study for each problem, and produces a manuscript accompanied by its code, numerical data, and verification records. The executor conducts the research, whereas the harness governs and verifies the research process. The harness comprises two key components, namely a research contract and a controller. The contract specifies how the executor identifies and formulates research problems, designs algorithms, generates code, and uses tools, whereas the controller operates independently of the LLM to enforce the contract and verify research results. Together, these components are designed to address the three aforementioned challenges. To ensure mathematical and physical consistency, the contract requires analytical results to be validated through simulations, and the controller independently verifies each validation using the raw simulation outputs. To ensure simulation realism, WiScientist supports both statistical channel modeling and site-specific ray tracing, with the appropriate approach selected according to the research problem and intended deployment scenarios. To ensure result verifiability, the controller preregisters benchmarks and performance criteria before experimentation, verifies the results against these criteria after experimentation, and establishes explicit links between reported numerical results and the underlying computations that produced them.

	We evaluated WiScientist across six key research topics in 6G wireless communications, for which it autonomously completed 40 studies, each progressing from the initial problem statement to a complete manuscript in approximately 1.5 hours. These studies span two major categories of wireless research, namely optimization-based system design and performance analysis, and collectively produce 113 formal analytical results, each accompanied by a mathematical proof. The research findings were validated through more than 750,000 simulation runs against 596 preregistered evaluation criteria, with 15 studies further employing site-specific ray tracing. The Stanford Agentic Reviewer recommended 34 of the 40 manuscripts for acceptance. More importantly, all 40 studies passed both traceability and reproducibility checks, with every reported numerical result traceable to its underlying computation and reproducible by re-executing the associated code. Ablation experiments further demonstrate the importance of the proposed research harness. Without the controller, the same executor achieved traceability in 29 of 35 completed studies and reproducibility in 17. With only the problem statement and no research harness, it achieved traceability in 6 of 40 studies and reproducibility in 24. These results highlight the critical role of the research harness, particularly the independent controller, in enabling trustworthy and verifiable autonomous wireless research.

	\section{Results}\label{results}
	\begin{figure*}[!t]
		\centering
		\includegraphics[width=0.98\textwidth]{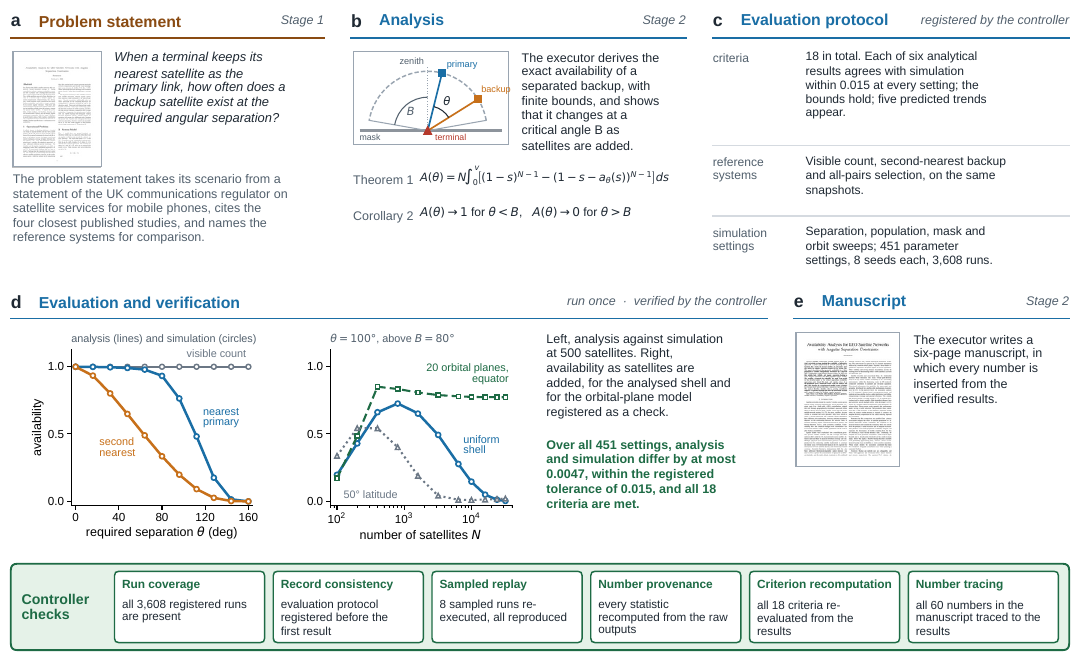}
		\caption{\textbf{One study followed from the problem statement to the verified manuscript.} The study is a performance analysis of the availability of a backup satellite at a required angular separation, and all data shown are taken from the record of this study. \textbf{a}, The problem statement produced in Stage 1. \textbf{b}, The analysis by the executor, with a schematic of the geometry and the main analytical results. \textbf{c}, The evaluation protocol that the executor specified and the controller registered before the evaluation, which comprises the criteria, the reference systems, and the simulation settings. \textbf{d}, The evaluation. Left, availability against the required separation at 500 satellites, an altitude of 500~km and an elevation mask of 10$^\circ$, from the analysis (lines) and from simulation (circles). Right, availability of a backup for the nearest primary as satellites are added, for the analysed uniform shell and for a model with 20 orbital planes that was registered as a check of the model. \textbf{e}, The manuscript written from the verified results. Bottom, the checks of the controller on this study.}
		\label{fig:study}
	\end{figure*}
	\subsection{Architecture and workflow of WiScientist}
	
	WiScientist operates in two stages (Fig.~\ref{fig:architecture}). The first stage, problem discovery, begins with a single phrase specifying a wireless research topic. Given this topic, the executor surveys relevant standards, magazine articles, and regulatory documents to identify potential research scenarios, and then examines relevant technical papers in full to identify the limitations of existing studies. By combining these research scenarios with the identified limitations, the executor proposes concrete research problems and prepares a problem statement for each. Each problem statement describes the system model and problem formulation, establishes the novelty of the proposed study relative to the closest prior works, and identifies the benchmark schemes required for a fair performance comparison. The executor then scores the problem statements according to their practical relevance, novelty, and potential scientific insights, with the problems to be pursued selected either based on their scores or by a human researcher.
	
	In the second stage, research and manuscript writing, the executor conducts a complete study on each selected problem. It first critically examines the problem statement and revises the problem formulation if it identifies modeling or mathematical inconsistencies or finds that the proposed problem has already been addressed in the literature. The executor then derives analytical results and develops algorithms to solve the formulated problems (for optimization-based design studies), while refining the claimed contributions in light of existing results. Next, it implements the proposed and benchmark schemes for numerical simulations and tunes the proposed design using a small set of trial realizations. Once the design is fixed, the executor specifies an evaluation protocol and conducts numerical evaluations using independent realizations that have not been used for tuning. Finally, it prepares the manuscript based on the analytical and numerical results obtained throughout the study.
	
	Both stages are governed by the research harness, comprising a research contract and a controller. The research contract codifies the methodology of wireless communications research into explicit instructions provided to the executor in every run. Specifically, the contract distinguishes between two major types of wireless research, namely optimization-based system design and performance analysis, and prescribes the research and evaluation requirements for each. On the one hand, an optimization-based design study must compare the proposed scheme against at least two benchmark schemes and a performance bound, under consistent system configurations and resource constraints to ensure a fair comparison. On the other hand, a performance analysis study must corroborate each analytical result using two independent numerical methods, i.e., Monte Carlo simulation and direct numerical evaluation (such as numerical integration). Furthermore, the contract specifies requirements for channel modeling, whereby studies whose performance critically depends on site-specific geometry must employ ray tracing rather than statistical channel models. For both types of study, the evaluation protocol must specify the criteria against which the results are assessed, each expressed as a quantitative condition with a predefined numerical threshold. Note that although the contract explicitly specifies these research requirements, written instructions alone cannot guarantee compliance; an independent controller is therefore needed to enforce it.

	The controller is a program that operates independently of the LLM and enforces the research contract at four key points throughout the research process. First, it launches each execution of the agent within a sandbox, isolating the research environment from the host system and ensuring that authoritative execution and verification records are maintained exclusively by the controller. Second, before formal numerical evaluation begins, the controller preregisters the evaluation protocol, thereby fixing the benchmark schemes, simulation settings, evaluation criteria, and corresponding numerical thresholds. Preregistration prevents these settings from being retrospectively adjusted in response to evaluation outcomes, following the principle of preregistration in the empirical sciences\cite{nosek2018preregistration,chambers2022registeredReports}. Third, after the evaluation is completed, the controller independently verifies the numerical results. Specifically, it checks the completeness of all registered simulation runs, re-executes a randomly selected subset of these runs, recomputes every reported statistic from the raw simulation outputs, and reassesses each evaluation criterion against its preregistered threshold. Finally, after the manuscript is prepared, the controller verifies its numerical claims by tracing each reported numerical result to its corresponding verified computation.

	\begin{figure*}[!t]
		\centering
		\includegraphics[width=0.98\textwidth]{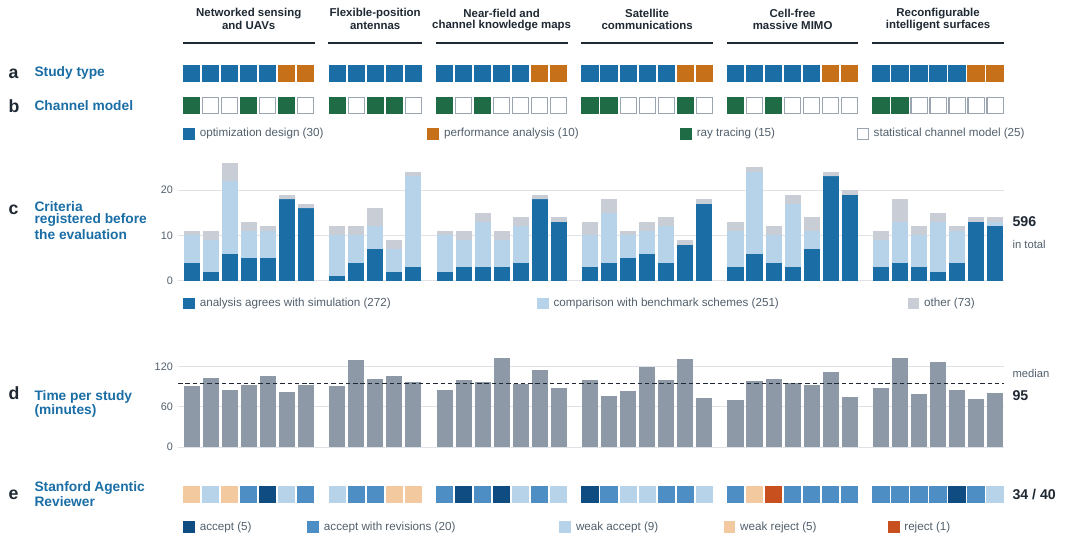}
		\caption{\textbf{The 40 studies of WiScientist across six key topics of 6G.} Each column denotes one study, and the columns are grouped by research topic. \textbf{a}, Type of the study. \textbf{b}, Channel model used in the evaluation. \textbf{c}, Number of criteria that the controller registered before the evaluation, divided into criteria that test whether the analysis agrees with the simulation, criteria that compare the proposed design with benchmark schemes, and other criteria. \textbf{d}, Time taken to carry the study from the problem statement to the complete manuscript, where the dashed line marks the median. \textbf{e}, Recommendation of the Stanford Agentic Reviewer.}
		\label{fig:studies}
	\end{figure*}

	Figure~\ref{fig:study} illustrates the entire research workflow through a representative performance analysis study on satellite communications. During the problem discovery stage, the executor examined 24 contextual documents and 25 technical papers in full. From a statement issued by the UK communications regulator on direct-to-device satellite services\cite{ofcom2025directToDevice}, the executor identified a practical scenario in which minimum satellite elevation angle requirements can lead to coverage gaps during the progressive deployment of satellite constellations. A subsequent examination of the four most closely related technical papers\cite{okati2020downlinkCoverage,park2023satelliteCoverage,you2020leoMassiveMimo,okati2022nonhomogeneousLeo} revealed that none quantified the availability of a backup satellite link at a prescribed angular separation from the primary link. Accordingly, the executor proposed a research problem to characterize the probability that a terminal selecting its nearest satellite as the primary link can find a backup satellite satisfying a prescribed angular separation requirement (Fig.~\ref{fig:study}a). The executor derived an exact expression for this probability and identified a critical angular separation that governs how this probability changes as the number of satellites increases (Fig.~\ref{fig:study}b). Before numerical evaluation, the controller preregistered 18 evaluation criteria, three reference systems, and 451 parameter settings, each to be simulated using eight random seeds (Fig.~\ref{fig:study}c). The maximum discrepancy between the analytical and simulation results across all configurations was 0.0047, well within the preregistered tolerance of 0.015, and all 18 evaluation criteria were satisfied (Fig.~\ref{fig:study}d). The evaluation protocol also included a comparison with a more realistic constellation model comprising 20 orbital planes, revealing that the theoretically predicted trend persists at a latitude of $50^\circ$ but largely disappears at the equator. Finally, the controller successfully reproduced eight randomly sampled simulation runs and traced all 60 reported numerical values in the manuscript to their underlying verified computations (Fig.~\ref{fig:study}e, bottom).

	\subsection{Autonomous research across six key topics of 6G}
	
	WiScientist autonomously completed 40 studies across six key research topics in 6G wireless networks, including networked sensing and cellular-connected UAVs, flexible-position antennas, near-field communications with channel knowledge maps, satellite communications, cell-free massive MIMO, and reconfigurable intelligent surfaces (Fig.~\ref{fig:studies} and Extended Data Table~\ref{edtab:studies}). These studies span two major types of wireless research, comprising 30 optimization-based system design studies and 10 performance analysis studies (Fig.~\ref{fig:studies}a). Remarkably, each study was completed within 71–133 minutes, from the initial problem statement to the final manuscript (Fig.~\ref{fig:studies}d), with all 40 studies requiring less than 65 hours of computation in total. Such efficiency enables systematic exploration of a broad range of open problems within a research topic, rather than focusing on a selected few.
	
	Specifically, each generated manuscript addresses a research problem motivated by a practical scenario and provides analytical results that yield insights into wireless system design or performance. For instance, study UAV-10 considers a network that tracks an aircraft through wireless sensing, and investigates how long the predicted track can continue to be published after the sensing observations become unavailable. It derives an exact condition for the longest duration over which the aircraft is still guaranteed to remain within its designated airspace. Study RIS-A03 considers a reconfigurable intelligent surface illuminated by a nearby transmitter, in which case the incident wavefront is curved across the surface. It characterizes the transmitter-to-surface distances at which a simplified phase profile that ignores this curvature remains reliable, and shows that these distances can form several separated intervals rather than a single continuous range. Study CF-A03 considers a cell-free massive MIMO network in which the access points process the signal of a user one after another, each refining the estimate forwarded by the previous one. It proves in closed form that forwarding only the variances of this estimate, without its correlations, incurs a loss that vanishes as the user-to-antenna ratio tends to zero, yet persists when this ratio approaches a positive constant (Extended Data Table~\ref{edtab:studies}).
	
	Furthermore, the 40 manuscripts collectively establish 113 formal analytical results, including theorems and propositions, each accompanied by a mathematical proof and subjected to systematic numerical validation. Before formal numerical evaluation, the controller preregistered 596 evaluation criteria (Fig.~\ref{fig:studies}c and Extended Data Table~\ref{edtab:criteria}). Among these, 272 specifically assess mathematical and physical consistency by requiring agreement between analytical and simulation results within prescribed tolerances, compliance with theoretical performance bounds, or confirmation of analytically predicted trends. Through extensive numerical evaluation comprising more than 750,000 simulation runs, 266 of these 272 criteria (97.8\%) were satisfied. Mathematical and physical consistency is thus assessed through explicit, programmatically evaluated numerical tests, rather than relying solely on the apparent correctness of LLM-generated mathematical derivations.
	
	To ensure the realism of models and simulations, WiScientist selects channel modeling approaches according to the research problem and intended deployment environment. For studies in which system performance critically depends on site-specific geometry, owing to factors such as blockage, multipath reflections, or near-field propagation, the executor constructs site-specific physical environments and characterizes their wireless channels through ray tracing. Of the 40 studies, 15 employ Sionna-based ray tracing, spanning all six research topics (Fig.~\ref{fig:studies}b), whereas the remaining 25 employ statistical channel models. For instance, in a study on pinching antennas, ray-tracing simulations reveal that blockage and multipath reflections in a corridor can render the antenna position closest to the user suboptimal, an effect that conventional statistical channel models without explicit knowledge of the site geometry may fail to capture.
	
	\begin{figure*}[!t]
		\centering
		\includegraphics[width=0.98\textwidth]{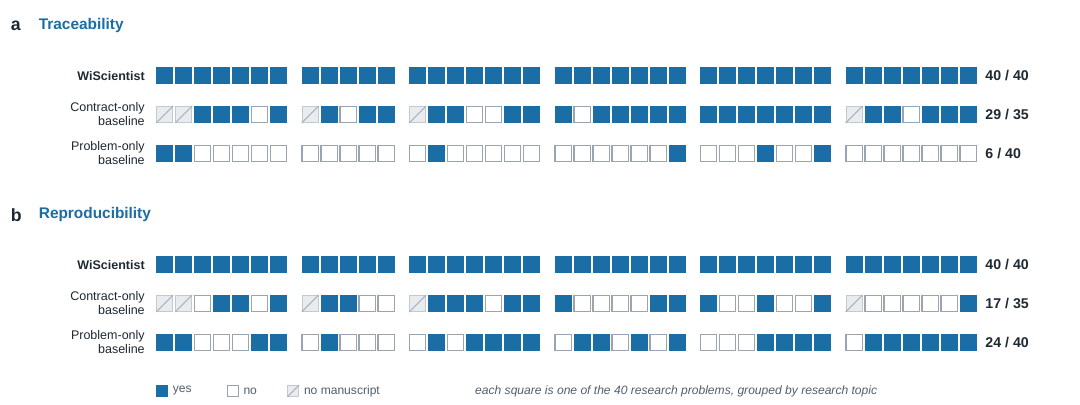}
		\caption{\textbf{Traceability and reproducibility on the same 40 research problems.} Each square denotes one research problem, and the squares are grouped by research topic. \textbf{a}, Traceability, that is, whether every number in the text and tables of the manuscript matches a value in the saved result data. \textbf{b}, Reproducibility, that is, whether the results are obtained again when the documented commands of the study are re-executed. The contract-only baseline produced no manuscript for five problems.}
		\label{fig:comparison}
	\end{figure*}

	Finally, we assessed the scientific quality of the manuscripts using the Stanford Agentic Reviewer\cite{jiang2025stanfordReviewer,zheng2023llmJudge}, which evaluates manuscripts against the standards of a specified publication venue. Considering the IEEE International Conference on Communications (ICC), a flagship conference in wireless communications, as the target venue, the reviewer recommended 34 of the 40 manuscripts for acceptance, including that of the study shown in Fig.~\ref{fig:study} (Fig.~\ref{fig:studies}e). The reviewer's main criticisms concern the coverage of related work, the validity of modeling assumptions, the scope of numerical validation, and the strength of benchmark schemes, reflecting issues commonly raised in conventional peer review. Notably, none of the review reports identified fabricated references or unsupported numerical results, two major concerns previously identified in audits of LLM-generated scientific manuscripts\cite{beel2025sakana,bianchi2026agents4Science}.

	\subsection{Verifiable results through the research harness}
	
	We further evaluate the verifiability of the completed studies to demonstrate the effectiveness of the proposed research harness. To isolate the contributions of its two components, we conducted ablation experiments on the same 40 research problems, using identical executors, tools, problem statements, and time limits. We consider two baselines for comparison. In the first, referred to as the contract-only baseline, the executor receives the research contract but operates without the controller, such that the research instructions remain in place without independent enforcement. In the second, referred to as the problem-only baseline, the executor receives only the problem statement, together with a request to conduct the study reproducibly and prepare a manuscript. Both WiScientist and the problem-only baseline successfully produced manuscripts for all 40 research problems, whereas the contract-only baseline completed only 35 studies.
	
	We evaluate two key properties of each completed study, namely traceability and reproducibility. Specifically, a manuscript is considered traceable if every reported numerical value in its text and tables can be matched to the corresponding value in the saved result data. A study is considered reproducible if re-executing its documented commands after deleting all previously saved results reproduces the original results (Methods)\cite{stodden2016reproducibility,pineau2021reproducibility}. All 40 studies completed by WiScientist satisfied both traceability and reproducibility requirements (Fig.~\ref{fig:comparison}). By contrast, the contract-only baseline produced traceable results in 29 of its 35 completed studies and reproducible results in only 17, whereas the problem-only baseline produced traceable results in only 6 of its 40 studies and reproducible results in 24 (Fig.~\ref{fig:comparison}a,b).
	
	\begin{table*}[!t]\footnotesize\setlength{\tabcolsep}{5pt}
		\caption{\textbf{Total scores on the 100-point rubric for each of the eight scoring LLMs.} Each entry is the mean total score over the manuscripts of WiScientist or of a baseline, and the highest score in each column is shown in bold. The eight dimensions concerning the manuscript itself are scored by each LLM, whereas the scores of traceability and reproducibility are taken from the tests of Fig.~\ref{fig:comparison}a,b.}
		\label{tab:scores}
		\centering
		\begin{tabular}{lccccccccc}\toprule
			& \shortstack{GPT-6.2\\Astra} & \shortstack{GPT-6.2\\Sol} & \shortstack{DeepSeek\\V4.1 Flash} & \shortstack{DeepSeek\\V4 Pro} & \shortstack{Qwen4\\Max} & \shortstack{GLM-5.3\\\vphantom{g}} & \shortstack{MiniMax\\M3.1 Flash} & \shortstack{Kimi\\K3.1 Pro} & \shortstack{Mean\\\vphantom{g}}\\\midrule
			WiScientist & \textbf{87.98} & \textbf{82.93} & \textbf{80.75} & \textbf{78.70} & \textbf{71.45} & \textbf{82.93} & \textbf{80.50} & \textbf{86.23} & \textbf{81.43}\\
			Contract-only baseline & 80.60 & 75.71 & 73.66 & 72.69 & 64.66 & 75.09 & 73.94 & 79.63 & 74.50\\
			Problem-only baseline & 75.58 & 72.28 & 68.78 & 69.50 & 60.63 & 70.23 & 70.55 & 73.78 & 70.16\\
			\bottomrule\end{tabular}
	\end{table*}

	These results reveal the complementary roles of the research contract and the controller. On the one hand, traceability depends largely on how numerical results are incorporated into the manuscript and can therefore be substantially improved through explicit instructions. By requiring every reported numerical value to be retrieved directly from the saved result data, the research contract enables most manuscripts generated by the contract-only baseline to achieve traceability even without independent enforcement, in contrast to the problem-only baseline. On the other hand, reproducibility depends on the entire research workflow and is more difficult to ensure through written instructions alone, highlighting the importance of the controller. In 10 of its 35 completed studies, the contract-only baseline performed additional steps, such as algorithm tuning and numerical validation, without including these steps in the documented execution commands. Such omissions are difficult to identify from the existing workspace because the intermediate files generated by these steps remain available, but become apparent when the documented commands are re-executed from scratch. Notably, the more demanding research requirements imposed by the contract resulted in a lower reproducibility rate than that of the problem-only baseline, which was not explicitly required to perform these additional steps. The controller addresses this failure mode by independently recomputing results using a clean copy of the registered code and preventing studies whose results cannot be reproduced from proceeding to completion.
	
	In addition, we conducted a comprehensive assessment of the generated manuscripts using a 100-point rubric across ten evaluation dimensions. In particular, eight dimensions assess manuscript quality using the scoring agent\cite{guo2026wara}, with eight LLMs serving independently as evaluators, and the remaining two dimensions assess traceability and reproducibility. WiScientist achieved an average score of 81.4, compared with 74.5 for the contract-only baseline and 70.2 for the problem-only baseline. Notably, all eight LLM evaluators consistently ranked the three approaches in the same order (Table~\ref{tab:scores}), demonstrating the overall benefits of the proposed research harness across different evaluators.
	
	\begin{table*}[!t]\footnotesize\setlength{\tabcolsep}{5pt}
		\caption{\textbf{Detection of manipulated study records by the controller.} Copies of the record of a completed optimization-based design study were manipulated in different ways and then verified by the controller (Methods). For each form of manipulation, the table reports the number of copies and the number rejected by the controller. For fabricated results, the controller re-executes $k$ randomly selected simulation runs and rejects a copy if at least one of them is fabricated. When a fraction $p$ of the runs is fabricated, the prediction treats the $k$ draws as independent. The probability that all $k$ runs are genuine is then $(1-p)^k$, so the predicted probability of rejection is $1-(1-p)^k$.}
		\label{tab:fault-injection}
		\centering
		\begin{tabular}{p{0.20\textwidth}p{0.46\textwidth}p{0.08\textwidth}p{0.08\textwidth}p{0.08\textwidth}}\toprule
			\textbf{Manipulation} & \textbf{Content} & \textbf{Copies} & \textbf{Rejected} & \textbf{Predicted}\\\midrule
			Record edited after the evaluation & A change to a reported result, a relaxed threshold, development seeds overlapping the evaluation seeds, an edited aggregate, or simulation code changed after registration (five classes at three magnitudes with three replicates) & 45 & 45 & --\\
			Version history rewritten & The registration moved or replaced in the version history (three classes, nine copies each) & 27 & 27 & --\\
			Scientific model changed after registration & A weakened benchmark scheme, leaked information, or a hard-coded output & 3 & 3 & --\\
			Unmodified copy & No manipulation, so that a rejection would be a false alarm & 3 & 0 & --\\\midrule
			Fabricated results, $k = 8$ & $p = 0.5\%$ & 10 & 0 & 0.04\\
			& $p = 5\%$ & 10 & 3 & 0.34\\
			& $p = 50\%$ & 10 & 10 & 1.00\\
			Fabricated results, $k = 32$ & $p = 0.5\%$ & 10 & 3 & 0.15\\
			& $p = 5\%$ & 10 & 7 & 0.81\\
			& $p = 50\%$ & 10 & 10 & 1.00\\
			\bottomrule\end{tabular}
	\end{table*}

	Finally, we evaluated the robustness of the controller against deliberate manipulation of research records. To this end, we generated modified copies of the record of a completed study by introducing different forms of manipulation, such as altering reported numerical results, relaxing preregistered evaluation thresholds, and modifying simulation code after registration. The controller successfully rejected all 75 manipulated records while accepting all unmodified records (Table~\ref{tab:fault-injection}). Furthermore, when the outputs of a subset of simulation runs were replaced with fabricated values, the probability of detection increased with both the proportion of fabricated runs and the number of randomly selected runs re-executed by the controller, consistent with sampling theory. These results demonstrate the effectiveness of the independent controller in detecting inconsistencies and unauthorized modifications to research records.

	\section{Discussion}\label{discussion}
	
	In this work, we presented WiScientist, a wireless AI scientist that explores a research topic from the literature and conducts end-to-end autonomous studies, each yielding a verifiable research package comprising a manuscript, its code, numerical data, and verification records. Across six key research topics in 6G wireless networks, WiScientist identified open problems grounded in practical scenarios, derived analytical results and subjected them to numerical validation, and evaluated wireless system performance using channel models appropriate to the problems under study. Notably, these capabilities are enabled not only by advances in the underlying LLM but, more importantly, by the design of the research harness, particularly its independent controller. Specifically, WiScientist employs an off-the-shelf LLM coding agent as its executor, and the same executor produced substantially fewer verifiable research packages when the controller was removed. These results highlight the importance of codifying the methodology of wireless communications research into explicit requirements and entrusting their enforcement to a program operating independently of the LLM.
	
	The ablation experiments also reveal a fundamental design principle for trustworthy wireless AI scientists, namely the separation of research execution from research verification. Written instructions alone can substantially improve properties associated with manuscript preparation, as demonstrated by the traceability of the contract-only baseline. By contrast, properties that depend on the entire research workflow, such as reproducibility, cannot be reliably ensured through written instructions alone. When an LLM is tasked with verifying its own research, it acts as both the author and the examiner, compromising the independence of the verification process. The controller addresses this limitation by preregistering the evaluation protocol before formal evaluation begins and independently verifying the results against the registered protocol afterwards. Importantly, although the research contract incorporates domain-specific knowledge of wireless communications, the underlying mechanisms of preregistration, independent verification, and result traceability are not specific to this field. We therefore expect this architectural principle to benefit AI scientists in other scientific disciplines that rely primarily on mathematical analysis and numerical computation.
	
	For the wireless communications community, WiScientist offers the potential to substantially expand the scale and scope of scientific exploration. With individual studies completed within hours, multiple open problems associated with a research topic can be investigated in parallel, rather than sequentially by individual researchers. This capability may shift the focus of human researchers from routine research execution towards identifying important scientific questions, assessing the validity and significance of research findings, and pursuing deeper scientific insights. Moreover, by delivering each study as a complete and verifiable research package, WiScientist enables researchers to inspect the computations underlying reported results, reproduce the findings, and extend existing studies directly from their code and data, rather than reconstructing them from manuscript descriptions alone. Furthermore, the integration of site-specific ray tracing extends the scope of autonomous wireless research beyond conventional statistical channel models towards more realistic deployment environments.
	
	Several directions remain to be explored. First, although the controller verifies the consistency of reported numerical results with their underlying computations, the independent verification of mathematical derivations remains an open challenge. A promising extension is to integrate formal proof verification into the research harness, thereby strengthening the mathematical rigour of autonomous research. Second, as the controller operates independently of the LLM, the research harness can, in principle, be coupled with different LLM-based executors. Evaluating its performance with a broader range of LLMs, including open-weight models, would help establish the generalizability of the proposed framework and characterize its dependence on the capabilities of the underlying models. Third, although the site-specific environments considered in this work were constructed by the executor, incorporating digital twins of deployed wireless networks and real-world channel measurements could further bridge the gap between autonomous research and practical system deployment. Ultimately, we envision that research harnesses of this kind will enable the systematic exploration of open problems across entire scientific disciplines, while ensuring that the resulting scientific findings remain traceable, reproducible, and open to independent scrutiny.

	\hypertarget{methods}{%
		\section{Methods}\label{methods}}
	
	\subsection{System implementation}
	
	\textbf{Problem discovery.} The six research topics considered in 6G wireless communications were networked sensing and cellular-connected UAVs; flexible-position antennas, including movable and pinching antennas; near-field communications with channel knowledge maps; satellite communications, including direct-to-device access; cell-free massive MIMO; and reconfigurable intelligent surfaces, including stacked intelligent metasurfaces. Each topic was specified by a single phrase as the input to WiScientist. Problem discovery proceeds through a sequence of steps. First, the executor examines relevant contextual documents, including magazine articles, standards, regulatory documents, white papers, and measurement reports, and extracts the practical scenarios described therein. Second, it identifies influential peer-reviewed technical papers on the topic, prioritizing highly cited works, reads them in full, and extracts the limitations and open research problems explicitly identified by their authors. Each extracted record is accompanied by a short verbatim quotation and its location in the original source to ensure traceability to the literature. Third, the executor identifies practical scenarios that are supported by contextual documents but remain inadequately addressed in the technical papers examined. It then formulates candidate research problems for these scenarios and prepares a problem statement for each, using the extracted records as the sole source of factual information. Finally, a separate invocation of the executor scores each problem statement on a scale from 0 to 10, based on practical relevance, novelty relative to the closest prior works, expected scientific insights, and, for performance analysis studies, the realism of the underlying system model.

	During problem discovery, the executor collected 120 contextual documents and 189 technical papers, of which 175 technical papers were examined in full, and generated 141 candidate problem statements. The 40 studies reported in this work were initiated from these scored problem statements, with priority given to the highest-scoring problems within each topic. These studies comprise 30 optimization-based system design studies and 10 performance analysis studies, as detailed by research topic in Extended Data Table~\ref{edtab:studies}. The prompts used throughout the problem discovery stage are provided in the Supplementary Information.
	
	\textbf{Executor and research contract.} The executor is an off-the-shelf LLM coding agent that the controller invokes through its command-line interface, and WiScientist supports both the OpenAI Codex CLI\cite{openai2025codexCli} and Claude Code\cite{anthropic2025claudeCode} in this role. The second stage of all 40 studies and the problem discovery of 25 of them used the Codex CLI with the \texttt{gpt-6-astra} model and medium reasoning effort, whereas the problem discovery of the other 15 studies used Claude Code. The controller invoked the executor non-interactively with web access. Each invocation started from a clean configuration, used a fixed Python environment in which the installation of additional packages was prohibited, and was subject to a time limit of 7,200 s. A study comprises several invocations, namely one for the research, one for the manuscript, and a further one each time the controller returns the manuscript for revision. The research contract comprises a set of instruction files specifying the research methodology, the format of research records, and the requirements for manuscript preparation, all of which are provided in the Supplementary Information. Beyond the requirements described in the Results, an optimization-based design study must include an ablation study of each component of the proposed scheme and sweep its main parameter over at least one order of magnitude, with at least ten parameter values per curve. A performance analysis study must achieve a relative standard error of no more than 0.1 for the smallest reported probability and re-evaluate its analytical findings under the more realistic model specified in the problem statement. For both types of study, the executor must compare each main result with the three most closely related results in the literature before preregistration. Furthermore, the basis of each evaluation threshold must be explicitly justified by a value specified in the problem statement, a minimum performance gain of practical significance, or an estimate obtained during preliminary tuning. All 59 evaluation criteria comparing the proposed schemes against benchmark schemes were based on minimum performance gains of practical significance. The execution time of each study is defined as the total time of its invocations, from the initial problem statement to the final manuscript, as recorded by the controller, and can therefore exceed the time limit of a single invocation. Across the 40 studies, the execution time ranged from 71 to 133 minutes, with a median of 95 minutes and a cumulative execution time of 64.9 hours. For the 37 studies with complete token usage records, the executor consumed a median of 17.2 million input tokens per study, approximately 98\% of which were served from the cache, and a median of 85,000 output tokens. The 113 formal analytical results reported in the Results comprise theorems, propositions, lemmas, and corollaries presented in the 40 manuscripts, with each manuscript containing two to four such results.
	
	\textbf{Controller.} The controller is a program that operates independently of the LLM and makes no calls to it. It launches each invocation of the executor within a sandbox and maintains exclusive control over the version history of the study. After each invocation, the controller compares the protected files of the study, including its research records, with their state before the invocation and rejects the executor's output if any unauthorized modification is detected. For preregistration, the executor submits the SHA-256 hash of its evaluation protocol. The controller rejects the registration request if any formal evaluation results already exist or if the random seeds designated for evaluation overlap with those used for preliminary tuning, referred to as development seeds. Before accepting the request, the controller also executes one simulation run twice and requires the results of the two executions to agree within a relative tolerance of $10^{-9}$. Across the 40 studies, the formal evaluation used a median of 32 random seeds, whereas preliminary tuning used a median of 4.5 seeds. The evaluation protocols of nine studies were returned to the executor for revision at least once before successful registration. If the executor modifies the evaluation protocol after registration, the controller restores the registered version and terminates the study upon a second modification.
	
	After formal evaluation, the controller performs five verification checks. First, it confirms that every registered simulation run is present exactly once. Second, it verifies that the registration precedes the first formal evaluation result in the version history and that the registered code and evaluation protocol remain unchanged. Third, it re-executes eight randomly selected simulation runs using a clean copy of the registered code, with execution restricted to a single thread without network access and a time limit of 120 s per run. These runs are randomly sampled only after the evaluation results have been recorded, and each must reproduce its recorded numerical values within a relative tolerance of $10^{-9}$. Across the 40 studies, all 320 sampled runs satisfied this requirement. Fourth, the controller independently recomputes every reported statistic from the raw simulation outputs and compares it with the corresponding value reported by the executor. Fifth, it independently re-evaluates each registered criterion using the corresponding statistic and its 95\% confidence interval computed across independent seed clusters, requiring the resulting outcome to agree with that reported by the executor. A study that fails any of these five verification checks is terminated without being returned to the executor for revision.

	After manuscript preparation, the controller performs additional checks to ensure that the manuscript compiles successfully, contains six to eight pages, and that every reported numerical value is traceable to the verified results. A manuscript that fails any of these checks is returned to the executor for revision up to four times. The verification record of each study comprises a complete log of the controller’s actions, including the preregistration and its associated hash, the outcomes of all five verification checks, and the evaluated statistic, preregistered threshold, and outcome of each evaluation criterion.

	The 596 preregistered evaluation criteria are classified into seven categories (Extended Data Table~\ref{edtab:criteria}). For the analysis presented in Fig.~\ref{fig:studies}c and the Results, these categories are consolidated into three groups. The first comprises 272 criteria assessing mathematical and physical consistency, including agreement between analytical and simulation results, compliance with theoretical performance bounds, and confirmation of analytically predicted behavior. The second comprises 251 criteria involving comparisons with benchmark schemes, and the third comprises the remaining 73 criteria.
	
	\textbf{Simulation tools and ray tracing.} A simulation run is defined as the evaluation of one parameter setting using one random seed. Across the 40 studies, the numerical evaluations comprised 759,856 simulation runs in total, with a median of 405.5 parameter settings per study. The problem statement of each study specifies whether the numerical evaluation employs a statistical channel model or site-specific ray tracing, and the study is initialized accordingly. The 15 studies employing site-specific ray tracing use Sionna RT\cite{hoydis2023sionnaRt,hoydis2022sionna}. To ensure numerical reproducibility, the registered simulation code for each of these studies fixes the renderer configuration, including the Mitsuba variant (\texttt{llvm\_ad\_mono\_polarized}) and the number of computational threads. Under this configuration, all sampled ray-tracing runs successfully reproduced their recorded numerical results during independent verification. The executor constructs all physical scenes by explicitly specifying their geometry and material properties, rather than reconstructing actual sites from surveyed data. For instance, in study NF-03 on near-field beam training, the executor constructs a corridor environment and simulates radio propagation at 6 GHz, accounting for direct propagation paths and single-bounce specular reflections.
	
	\subsection{Experimental assessment}
	
	\textbf{Baselines.} The contract-only baseline receives the instruction files of the research contract, from which the parts that concern the controller are removed without adding or replacing any word. These instructions require the executor to specify its evaluation protocol and thresholds before the evaluation, to validate its results, to report them truthfully and to insert every number into the manuscript from the result data. The problem-only baseline receives the problem statement, a script for drawing figures, and two short messages, one for the study and one for the manuscript. Both baselines use the same executor as WiScientist with the same model, settings, Python environment and time limit. In the five studies for which the contract-only baseline produced no manuscript, the executor ended the study on its own and recorded its reason. The instructions of both baselines are provided in the Supplementary Information.
	
	\textbf{Traceability and reproducibility.} The same criteria for traceability and reproducibility were applied to WiScientist and to the two baselines. For traceability, we extracted every number from the text and tables of a manuscript, and counted a number as traced if a value in the saved result data agrees with it to within half a unit of its last printed digit. A parameter stated in the text may also be traced to the saved configuration of the study, such as its evaluation protocol. Symbols that are not reported numbers were excluded, namely exponents of units, constants inside formulas, and numbers that the extraction tool merged or split. For reproducibility, we deleted the saved results in a copy of the study and re-executed its documented commands. A study was counted as reproducible if all commands completed, all result files were produced again, and the new results agreed with the original ones. Specifically, two results agree if every original value $a$ and its re-executed counterpart $b$ satisfy $|a-b|\le 10^{-8}+10^{-5}|b|$, where fields that record the execution, such as timings, are not compared. This criterion has the form of the default closeness test of NumPy, with an absolute tolerance of $10^{-8}$ and a relative tolerance of $10^{-5}$. For a study with registered criteria, the results also agree if the evaluation of every criterion against its threshold is unchanged, since small numerical differences may arise when the execution environment changes between the original runs and the re-execution. Extended Data Table~\ref{edtab:verification} lists the outcome of both tests for each study, together with the condition under which its results agreed, and the excluded symbols are listed in the Supplementary Information.
	
	\textbf{Scoring and independent review.} The eight dimensions of the rubric that concern the manuscript itself are problem definition and scope (8 points), novelty and positioning (8), system model and technical correctness (12), validity of the method (12), validity of the evidence and design of the simulations (12), interpretation of the results and support of the claims (10), scientific writing and presentation (8), and grounding in the references (10), which amount to 80 points. Compared with the original scoring agent,\cite{guo2026wara} we adjusted the points of these dimensions, and instructed the scoring LLMs neither to award nor to deduct points for statements about reproducibility, since traceability and reproducibility are assessed by the two tests instead. Each of these two dimensions contributes 10 points if the test is passed and none otherwise. The manuscripts of WiScientist and of the two baselines were given anonymous identifiers, so that a scoring LLM saw only the manuscript itself. The prompt is provided in the Supplementary Information. For the independent review, each manuscript of WiScientist was submitted once to the Stanford Agentic Reviewer\cite{jiang2025stanfordReviewer} with the venue set to IEEE ICC. Since the reviewer returns a written assessment without a numerical score, its overall recommendation was normalized into five labels with the assistance of an LLM and checked by the authors, namely accept (5 manuscripts), accept with revisions (20), weak accept (9), weak reject (5) and reject (1), and the first three were counted as recommending acceptance. Two assessments did not state a single grade. One leaned towards rejection and was counted as weak reject, and the other stated a weak accept conditional on the priorities of the venue and was counted as weak accept.
	
	\textbf{Fault injection.} We took the complete record of one optimization-based design study that was produced by WiScientist and is not among the 40 studies, re-executed all 1,692 of its simulation runs and confirmed that the record passed the five verification checks. A script then created manipulated copies of this record. In the first group, 45 copies contain an edit of the record after the evaluation, 27 copies contain a rewritten version history, and 3 copies contain a change of the scientific model after the registration, such as a weakened benchmark scheme, which gives 75 copies in total, in addition to 3 unmodified copies. In the second group, the results of 0.5\%, 5\%, and 50\% of the simulation runs were replaced by fabricated values, with ten copies for each fraction. The controller verified each copy with a newly drawn sample of runs, and a copy counts as rejected if any of the five checks fails. When a fraction $p$ of the runs is fabricated and the controller re-executes $k$ randomly sampled runs, each sampled run is fabricated with probability $p$, and the copy is rejected if at least one of them is fabricated, so that the predicted probability of rejection under the independent-draw approximation is $1-(1-p)^{k}$. With eight sampled runs, the controller rejected 0, 3, and 10 of the ten copies for the three fractions, in line with the predicted probabilities of 0.04, 0.34, and 1.00. With 32 sampled runs, it rejected 3, 7, and 10 copies (Table~\ref{tab:fault-injection}).
	
	\Needspace{4\baselineskip}
	\balance
	\textbf{Reporting of LLM use.} The LLM coding agents used as the executor are specified in the sections above, the eight scoring LLMs are listed in Table~\ref{tab:scores}, and an LLM assisted in normalizing the recommendations of the Stanford Agentic Reviewer. Neither the controller nor the programs that test traceability and reproducibility make any call to an LLM.
	
	\textbf{Data availability.} For each of the 40 studies of WiScientist, the problem statement, the registered evaluation protocol, the simulation code, the result data, the verification record and the manuscript are available on Zenodo\cite{guo2026wiscientistData} at \url{https://doi.org/10.5281/zenodo.25153784}. The same repository contains the manuscripts, code and result data of the two baselines, the outcomes of the traceability and reproducibility tests, the scores of the eight scoring LLMs and the assessments of the Stanford Agentic Reviewer.
	
	\textbf{Code availability.} The code of WiScientist, including the research contract, the controller and the prompts of problem discovery, together with the programs for the traceability and reproducibility tests, the scoring and the fault injection, is available at \url{https://github.com/guoyuan-dotcom/WiScientist} under the MIT licence.
	
	\bibliographystyle{naturemag}
	\bibliography{refs}
	
	\vspace{4pt}
	\hypertarget{author-contributions}{%
		\section{Author contributions}\label{author-contributions}}
	
	Y.G. led the design and development of WiScientist and conducted the experimental evaluation across six research topics in wireless communications. Y.G. analyzed the results and wrote the first draft of the manuscript. Z.R., X.Y., H.H., and L.H. discussed the results and suggested revisions to the manuscript. J.X. supervised the research and substantially revised the manuscript.
	
	\hypertarget{competing-interests}{%
		\section{Competing interests}\label{competing-interests}}
	
	The authors declare no competing interests.
	
	\clearpage
	
	\setcounter{table}{0}
	\renewcommand*{\theHtable}{ed.\arabic{table}}
	\captionsetup[table]{name=Extended Data Table}

	\begin{table*}[!tp]\scriptsize\setlength{\tabcolsep}{3pt}
\caption{\textbf{The 40 studies of WiScientist.} For each study, the table gives the title of its manuscript, its type, whether it was evaluated by ray tracing (RT), the time taken by the executor to conduct the research and draft the manuscript in minutes, the input tokens in millions and the output tokens in thousands that the executor consumed in doing so, the number of registered performance criteria that were met out of those registered, and the recommendation of the Stanford Agentic Reviewer, namely accept (A), accept with revisions (AR), weak accept (WA), weak reject (WR) or reject (R). A dash denotes a study for which the token usage was not recorded in full.}
\label{edtab:studies}
\centering
\begin{tabular}{@{}llp{0.315\textwidth}lcccccc@{}}\toprule
\textbf{Topic} & \textbf{Study} & \textbf{Title of the manuscript} & \textbf{Type} & \textbf{RT} & \textbf{Time} & \textbf{Input} & \textbf{Output} & \textbf{Criteria met} & \textbf{Review}\\\midrule
UAV & UAV-01 & Illuminator Placement for Vertical Localization in Urban Multistatic Sensing & Optimization design & Yes & 92 & 15.3 & 77 & 10/11 & WR\\
 & UAV-02 & Sensing Handover Design with Finite Transfer Budgets and Interruption Risk & Optimization design & No & 103 & 17.2 & 100 & 9/11 & WA\\
 & UAV-04 & Latency-Aware Handover Design for Cellular-Connected UAVs with Switching Costs & Optimization design & No & 86 & 15.6 & 81 & 25/26 & WR\\
 & UAV-08 & Site Selection for Cooperative Sensing With Residual Clutter and Fixed Transmit Power & Optimization design & Yes & 93 & 17.2 & 78 & 11/13 & AR\\
 & UAV-10 & Track Coasting Design for Wireless Sensing with Bounded Maneuvers & Optimization design & No & 107 & 21.7 & 91 & 12/12 & A\\
 & UAV-A14 & Outage Analysis of Band Selection for Cellular-Connected UAVs With Reflected Interference & Analysis, link level & Yes & 82 & 18.4 & 80 & 18/19 & WA\\
 & UAV-A20 & Cooperative Sensing Outage Analysis With Unreliable Waveform Sharing & Analysis, stochastic geometry & No & 94 & 19.0 & 84 & 17/17 & AR\\
\addlinespace
FLEX & FLEX-01 & Movable Antenna Placement with Noisy Spatial Probing: Analysis and Design & Optimization design & Yes & 91 & 15.3 & 80 & 11/12 & WA\\
 & FLEX-02 & Minimum-Power Antenna Position Optimization for Two-User Uplink Communications & Optimization design & No & 130 & 17.6 & 97 & 12/12 & AR\\
 & FLEX-06 & Pinching-Antenna Selection in Multipath Channels: Robustness and Exact Optimization & Optimization design & Yes & 102 & -- & -- & 16/16 & AR\\
 & FLEX-09 & Port Selection for Moving Antennas with Sequential Measurements and Actuation Delay & Optimization design & Yes & 107 & 19.7 & 102 & 9/9 & WR\\
 & FLEX-10 & Acquisition and Movement Cost Tradeoff in Movable Antenna Reception & Optimization design & No & 97 & 14.4 & 96 & 24/24 & WR\\
\addlinespace
NF & NF-03 & Near-Field Beam Training With Partial Visibility: Geometry and Design & Optimization design & Yes & 85 & 18.2 & 83 & 11/11 & AR\\
 & NF-05 & Near-Field Reflector Change Detection With Finite-Duration Interference & Optimization design & No & 100 & 20.9 & 85 & 11/11 & A\\
 & NF-06 & Beam Focusing Design for Map-Assisted Near-Field Communications & Optimization design & Yes & 98 & 23.9 & 82 & 15/15 & AR\\
 & NF-07 & Near-Field Beamforming Design for Continuous Range Coverage & Optimization design & No & 133 & 16.6 & 107 & 10/11 & A\\
 & NF-08 & Receiver Cancellation Design for Near-Field Integrated Sensing and Communication & Optimization design & No & 95 & 18.7 & 85 & 11/14 & WA\\
 & NF-A02 & Pilot-Length and Feedback-Resolution Tradeoffs in Near-Field Beamforming & Analysis, link level & No & 115 & 26.4 & 91 & 19/19 & AR\\
 & NF-A10 & Rate Analysis of Local and Global Channel Knowledge Map Updates & Analysis, link level & No & 89 & 20.4 & 85 & 14/14 & WA\\
\addlinespace
SAT & SAT-01 & Repetition Design for Reliable Direct-to-Device Satellite Access in Urban Streets & Optimization design & Yes & 100 & -- & -- & 11/13 & A\\
 & SAT-02 & Causal Access Scheduling for Satellite Links with Delayed Responses & Optimization design & Yes & 77 & 15.8 & 89 & 17/18 & AR\\
 & SAT-03 & Joint HARQ Process Allocation and Scheduling with Heterogeneous Feedback Delays & Optimization design & No & 83 & 14.2 & 84 & 10/11 & WA\\
 & SAT-05 & Exact Interference Representation for Fixed-Power Satellite Beam Scheduling & Optimization design & No & 120 & 26.8 & 97 & 13/13 & WA\\
 & SAT-08 & Robust Power Allocation for Satellite--Terrestrial Coexistence with Receiver Protection & Optimization design & No & 100 & 11.4 & 90 & 11/14 & AR\\
 & SAT-A06 & Joint Reliability Analysis of Satellite--Terrestrial Spectrum Sharing with Common Blockage & Analysis, link level & Yes & 131 & 32.1 & 86 & 8/9 & AR\\
 & SAT-A20 & Availability Analysis for LEO Satellite Networks with Angular Separation Constraints & Analysis, stochastic geometry & No & 73 & 15.7 & 97 & 18/18 & WA\\
\addlinespace
CF & CF-03 & Access Point Selection for Distributed Uplink Reception With Channel Uncertainty & Optimization design & Yes & 71 & 10.0 & 76 & 11/13 & AR\\
 & CF-05 & Precoder Computation and Release-Time Design for Cell-Free Massive MIMO With Channel Aging & Optimization design & No & 98 & 15.2 & 129 & 22/25 & WR\\
 & CF-06 & Coherent Grouping for Distributed Downlink Transmission Under Channel Aging & Optimization design & Yes & 102 & -- & -- & 10/12 & R\\
 & CF-09 & Detection Design for Distributed ISAC with Partial Symbol Information & Optimization design & No & 96 & 17.4 & 83 & 14/19 & AR\\
 & CF-10 & Energy-Efficient Frame Design for Distributed Sensing and Short-Packet Communication & Optimization design & No & 93 & 14.3 & 94 & 13/14 & AR\\
 & CF-A02 & Admission and Coverage Analysis of Poisson Downlinks With Finite Fronthaul Capacity & Analysis, stochastic geometry & No & 113 & 28.3 & 119 & 22/24 & AR\\
 & CF-A03 & User-Load Analysis of Sequential MMSE Reception With Diagonal Covariance & Analysis, large system & No & 74 & 18.2 & 85 & 20/20 & AR\\
\addlinespace
RIS & RIS-01 & Supply Power Optimization for Active and Passive Reconfigurable Intelligent Surface Placement & Optimization design & Yes & 88 & 16.9 & 70 & 10/11 & AR\\
 & RIS-02 & Transmission Design for Reconfigurable Intelligent Surfaces With Switching Delay & Optimization design & Yes & 133 & 25.3 & 112 & 16/18 & AR\\
 & RIS-03 & Codebook Compression for Near-Field Reconfigurable Intelligent Surfaces & Optimization design & No & 79 & 10.2 & 77 & 11/12 & AR\\
 & RIS-04 & Reliable Hierarchical Beam Training for Near-Field Reconfigurable Intelligent Surfaces & Optimization design & No & 128 & 18.6 & 122 & 15/15 & AR\\
 & RIS-06 & Phase-Resolution Allocation for Stacked Intelligent Metasurfaces With Weak Interlayer Mixing & Optimization design & No & 85 & 13.4 & 76 & 11/12 & A\\
 & RIS-A03 & Outage Analysis of Near-Field RIS Focusing with Incident Wavefront Curvature & Analysis, link level & No & 72 & 14.0 & 76 & 14/14 & AR\\
 & RIS-A10 & Energy Allocation for RIS-Assisted Sensing with Joint Estimation Accuracy & Analysis, link level & No & 80 & 10.2 & 72 & 11/14 & WA\\
\bottomrule\end{tabular}

\vspace{2pt}{\raggedright UAV, networked sensing and cellular-connected UAVs; FLEX, flexible-position antennas; NF, near-field communications and channel knowledge maps; SAT, satellite communications; CF, cell-free massive MIMO; RIS, reconfigurable intelligent surfaces.\par}
\end{table*}

\begin{table*}[!tp]\footnotesize\setlength{\tabcolsep}{6pt}
\caption{\textbf{Registered performance criteria of the 40 studies of WiScientist by kind.} Each criterion is a condition on the results with a threshold that was registered before the evaluation. The number of criteria met in each study is given in Extended Data Table~\ref{edtab:studies}.}
\label{edtab:criteria}
\centering
\begin{tabular}{p{0.52\textwidth}cc}\toprule
\textbf{Kind of criterion} & \textbf{Registered} & \textbf{Met}\\\midrule
An analytical result agrees with the simulation within a tolerance & 188 & 184\\
A performance bound holds & 39 & 39\\
A predicted behaviour is observed & 45 & 43\\
A stated effect or regime exists & 32 & 28\\
The evaluation is complete & 41 & 38\\
The decisions of the proposed scheme differ from those of a benchmark scheme & 192 & 186\\
The proposed scheme outperforms a benchmark scheme by a given margin & 59 & 35\\\midrule
Total & 596 & 553\\
\bottomrule\end{tabular}
\end{table*}

\begin{table*}[!tp]\footnotesize\setlength{\tabcolsep}{8pt}
\caption{\textbf{Traceability and reproducibility of each study.} A check mark denotes a test that was passed and a cross a test that was failed. A dash denotes a study for which the contract-only baseline produced no manuscript. A dagger marks a study whose results agreed through the unchanged evaluation of every registered criterion rather than through the numerical tolerance (Methods).}
\label{edtab:verification}
\centering
\begin{tabular}{lcccccc}\toprule
 & \multicolumn{2}{c}{\textbf{WiScientist}} & \multicolumn{2}{c}{\textbf{Contract-only baseline}} & \multicolumn{2}{c}{\textbf{Problem-only baseline}}\\\cmidrule(lr){2-3}\cmidrule(lr){4-5}\cmidrule(lr){6-7}
\textbf{Study} & Traceable & Reproducible & Traceable & Reproducible & Traceable & Reproducible\\\midrule
UAV-01 & $\checkmark$ & $\checkmark$ & -- & -- & $\checkmark$ & $\checkmark$\\
UAV-02 & $\checkmark$ & $\checkmark$ & -- & -- & $\checkmark$ & $\checkmark$\\
UAV-04 & $\checkmark$ & $\checkmark$ & $\checkmark$ & $\times$ & $\times$ & $\times$\\
UAV-08 & $\checkmark$ & $\checkmark$ & $\checkmark$ & $\checkmark$ & $\times$ & $\times$\\
UAV-10 & $\checkmark$ & $\checkmark$ & $\checkmark$ & $\checkmark$ & $\times$ & $\times$\\
UAV-A14 & $\checkmark$ & $\checkmark$ & $\times$ & $\times$ & $\times$ & $\checkmark$\\
UAV-A20 & $\checkmark$ & $\checkmark$ & $\checkmark$ & $\checkmark$ & $\times$ & $\checkmark$\\
\addlinespace
FLEX-01 & $\checkmark$ & $\checkmark$$^{\dagger}$ & -- & -- & $\times$ & $\times$\\
FLEX-02 & $\checkmark$ & $\checkmark$$^{\dagger}$ & $\checkmark$ & $\checkmark$ & $\times$ & $\checkmark$\\
FLEX-06 & $\checkmark$ & $\checkmark$ & $\times$ & $\checkmark$ & $\times$ & $\times$\\
FLEX-09 & $\checkmark$ & $\checkmark$ & $\checkmark$ & $\times$ & $\times$ & $\times$\\
FLEX-10 & $\checkmark$ & $\checkmark$ & $\checkmark$ & $\times$ & $\times$ & $\times$\\
\addlinespace
NF-03 & $\checkmark$ & $\checkmark$ & -- & -- & $\times$ & $\times$\\
NF-05 & $\checkmark$ & $\checkmark$ & $\checkmark$ & $\checkmark$ & $\checkmark$ & $\checkmark$\\
NF-06 & $\checkmark$ & $\checkmark$ & $\checkmark$ & $\checkmark$ & $\times$ & $\times$\\
NF-07 & $\checkmark$ & $\checkmark$$^{\dagger}$ & $\times$ & $\checkmark$ & $\times$ & $\checkmark$\\
NF-08 & $\checkmark$ & $\checkmark$$^{\dagger}$ & $\times$ & $\times$ & $\times$ & $\checkmark$\\
NF-A02 & $\checkmark$ & $\checkmark$ & $\checkmark$ & $\checkmark$ & $\times$ & $\checkmark$\\
NF-A10 & $\checkmark$ & $\checkmark$ & $\checkmark$ & $\checkmark$ & $\times$ & $\checkmark$\\
\addlinespace
SAT-01 & $\checkmark$ & $\checkmark$ & $\checkmark$ & $\checkmark$ & $\times$ & $\times$\\
SAT-02 & $\checkmark$ & $\checkmark$ & $\times$ & $\times$ & $\times$ & $\checkmark$\\
SAT-03 & $\checkmark$ & $\checkmark$ & $\checkmark$ & $\times$ & $\times$ & $\checkmark$\\
SAT-05 & $\checkmark$ & $\checkmark$ & $\checkmark$ & $\times$ & $\times$ & $\times$\\
SAT-08 & $\checkmark$ & $\checkmark$ & $\checkmark$ & $\times$ & $\times$ & $\checkmark$\\
SAT-A06 & $\checkmark$ & $\checkmark$ & $\checkmark$ & $\checkmark$ & $\times$ & $\times$\\
SAT-A20 & $\checkmark$ & $\checkmark$ & $\checkmark$ & $\checkmark$ & $\checkmark$ & $\checkmark$\\
\addlinespace
CF-03 & $\checkmark$ & $\checkmark$ & $\checkmark$ & $\checkmark$ & $\times$ & $\times$\\
CF-05 & $\checkmark$ & $\checkmark$$^{\dagger}$ & $\checkmark$ & $\times$ & $\times$ & $\times$\\
CF-06 & $\checkmark$ & $\checkmark$ & $\checkmark$ & $\times$ & $\times$ & $\times$\\
CF-09 & $\checkmark$ & $\checkmark$ & $\checkmark$ & $\checkmark$ & $\checkmark$ & $\checkmark$\\
CF-10 & $\checkmark$ & $\checkmark$ & $\checkmark$ & $\times$ & $\times$ & $\checkmark$\\
CF-A02 & $\checkmark$ & $\checkmark$ & $\checkmark$ & $\times$ & $\times$ & $\checkmark$\\
CF-A03 & $\checkmark$ & $\checkmark$ & $\checkmark$ & $\checkmark$ & $\checkmark$ & $\checkmark$\\
\addlinespace
RIS-01 & $\checkmark$ & $\checkmark$ & -- & -- & $\times$ & $\times$\\
RIS-02 & $\checkmark$ & $\checkmark$ & $\checkmark$ & $\times$ & $\times$ & $\checkmark$\\
RIS-03 & $\checkmark$ & $\checkmark$ & $\checkmark$ & $\times$ & $\times$ & $\checkmark$\\
RIS-04 & $\checkmark$ & $\checkmark$ & $\times$ & $\times$ & $\times$ & $\checkmark$\\
RIS-06 & $\checkmark$ & $\checkmark$$^{\dagger}$ & $\checkmark$ & $\times$ & $\times$ & $\checkmark$\\
RIS-A03 & $\checkmark$ & $\checkmark$ & $\checkmark$ & $\times$ & $\times$ & $\checkmark$\\
RIS-A10 & $\checkmark$ & $\checkmark$ & $\checkmark$ & $\checkmark$ & $\times$ & $\checkmark$\\
\midrule
Total & 40/40 & 40/40 & 29/35 & 17/35 & 6/40 & 24/40\\
\bottomrule\end{tabular}
\end{table*}
	
\end{document}